\documentclass[journal]{IEEEtran}

\usepackage{xcolor,soul,framed} %,caption

\colorlet{shadecolor}{yellow}
\usepackage{graphicx}

\usepackage[cmex10]{amsmath}
\usepackage{array}
\usepackage{mdwmath}
\usepackage{mdwtab}
\usepackage{eqparbox}
\usepackage{url}
\usepackage{amssymb}
\title{Autonomous Multi-Agent Collaboration for Healthcare IoT Service Loops}

\author{Zhonghao Liu, Kangjie Feng, and Mohammad Shikh-Bahaei,~\IEEEmembership{Senior Member,~IEEE}%
\thanks{Zhonghao Liu, Kangjie.Feng, and Mohammad Shikh-Bahaei are with the Department of Engineering, King's College London, London, UK (emails: zhonghao.liu@kcl.ac.uk; kangjie.2.feng@kcl.ac.uk; m.sbahaei@kcl.ac.uk).}}

\begin{document}

\bstctlcite{}

\maketitle

\begin{abstract}
Healthcare IoT systems need to integrate contextual understanding, autonomous decision-making, and multi-agent collaboration to support complex service tasks in dynamic environments. Coordinating heterogeneous agents and jointly managing sensing, communication, computing, and control under changing task requirements and resource constraints remain key challenges. To address these challenges, this article presents an event-driven multi-agent framework for healthcare IoT that combines agent-side local intelligence with base-station-side global coordination. We introduce the framework’s main characteristics, hierarchical architecture, and key enabling technologies, and discuss how large language models support task understanding and autonomous execution within local teams. We further examine dynamic team formation, task and resource orchestration, and world-model-enabled prediction, together with feedback-driven updates to models and strategy libraries. A healthcare monitoring case study is presented to demonstrate the effectiveness of the proposed framework in supporting local autonomy and intra-team resource coordination. Finally, open problems and future research directions are discussed.
\end{abstract}


\IEEEpeerreviewmaketitle

\enlargethispage{10pt}

%%%%
% NOTE: Do not add an 'INTRODUCTION' section title. Instead, start the beginning of the first paragraph in \chapterinitial{} command; see below.
%%%%

\section{Introduction}
\label{sec:introduction}

Internet of Things (IoT) sensing, edge computing, and artificial intelligence provide a technological foundation for continuous monitoring, patient guidance, and medical supply delivery in healthcare environments. Existing multimodal biomedical models explore the joint interpretation of medical text, images, and other information~\cite{tu2024generalist}. Research on integrated sensing, communication, and computation addresses resource coordination across information acquisition, transmission, and processing~\cite{wen2025iscc}. Multi-agent research further incorporates foundation models to support semantic reasoning and collaboration~\cite{wang2026multiagent}, while frameworks such as AutoGen organize task execution through agent interaction and tool use~\cite{wu2024autogen}. These advances provide a foundation for healthcare agents to interpret service requirements, execute tasks autonomously, and respond to abnormal events, helping reduce reliance on continuous human supervision.

Applying these capabilities to continuously operating healthcare services also requires coordination between on-site execution and network resource allocation. When observations are incomplete or execution conditions change, agents must determine whether to acquire additional information, adjust their actions, or request assistance. Relying on the base station (BS) to analyze each situation and issue instructions may introduce communication and waiting delays, while fixed collaboration arrangements may struggle to accommodate changes in agent capabilities, workloads, and resource states. When multiple service tasks run concurrently, supporting a new task may also affect ongoing tasks. For potentially high-risk events, alerts and verification must be coordinated to avoid delaying notification while awaiting complete evidence. Limitations of large language models in clinical decision-making further motivate explicit boundaries between autonomous service execution and decisions requiring review by healthcare staff~\cite{hager2024clinical}. A key challenge is therefore to define the division of responsibilities between local autonomous adaptation and BS coordination, and to connect task execution, resource scheduling, and feedback-driven updates.

To address these challenges, this article proposes an event-driven multi-agent framework for healthcare IoT that combines local autonomous execution with global coordination at the base station. The framework coordinates sensing, collaborative execution, and resource allocation in response to task requirements and environmental changes, and uses execution feedback to improve subsequent decisions, enabling healthcare services to be delivered within response deadlines and resource constraints.

This article aims to answer the following questions:
\begin{enumerate}
    \item What key capabilities are required for healthcare multi-agent systems, and how should the architecture coordinate local autonomy with BS support?

    \item How can local agents interpret task requirements, invoke tools or execute strategies, and coordinate intra-team tasks and resources based on on-site feedback?

    \item How can the BS use world-model predictions to form teams and allocate resources, coordinate interactions among concurrent tasks, and improve subsequent orchestration through execution experience?
\end{enumerate}

To answer these questions, Section II presents the proposed service-loop framework and the division of responsibilities between local teams and the base station. Section III explains how local agents translate task requirements into executable actions and coordinate sensing, communication, computing, and control. Section IV describes team formation and resource orchestration, supported by a shared world model and execution feedback. Section V evaluates local autonomous execution and intra-team resource adaptation through a healthcare monitoring case study. Section VI discusses open challenges and future research directions, and Section VII concludes the article.

\begin{figure*}[!t]
    \centering
    \includegraphics[width=0.99\textwidth]{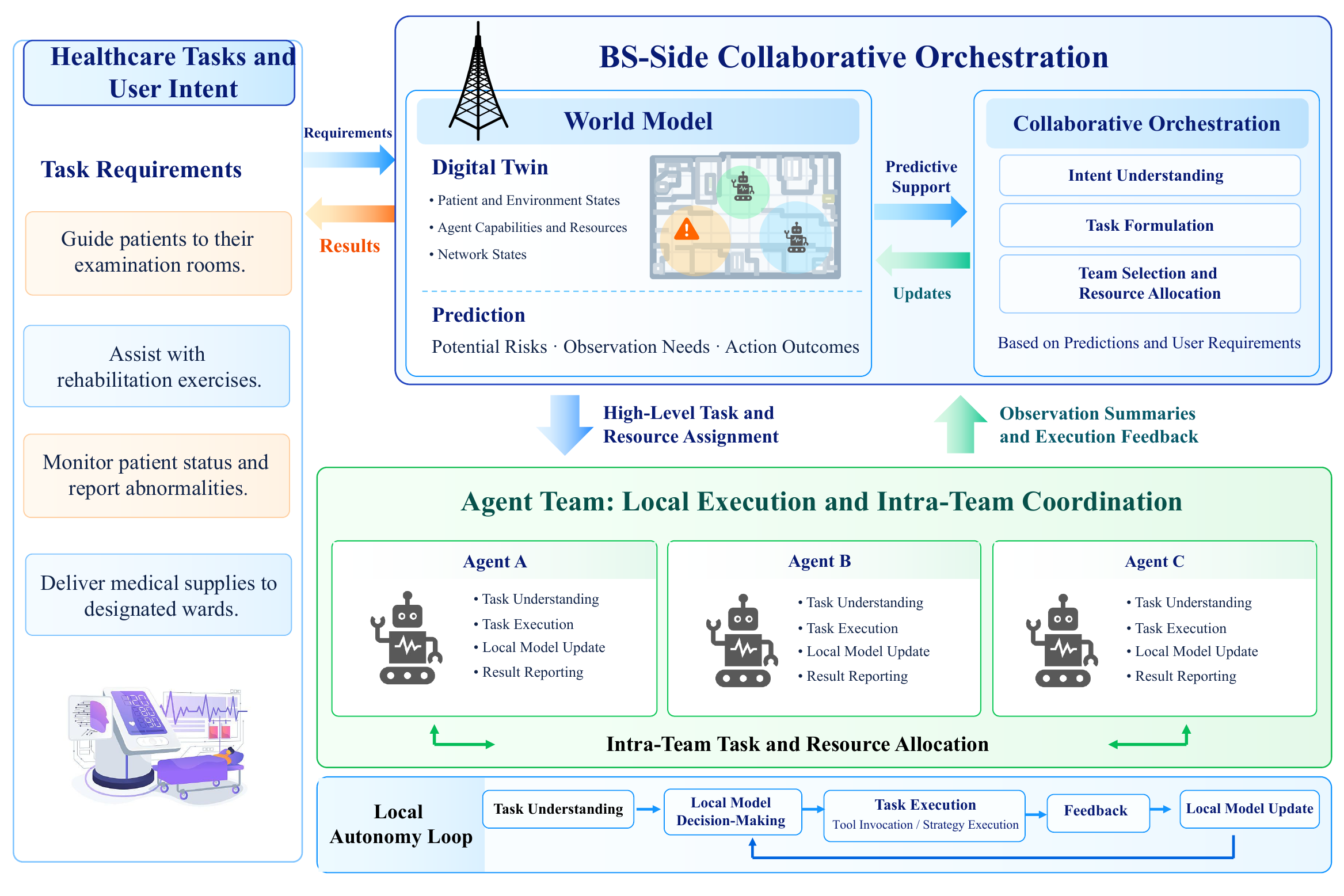}
    \caption{Architecture of the proposed framework.}
    \label{case_study_1}
\end{figure*}
%这部分目前写的有点多，后边考虑删部分内容
\section{Framework}
The framework coordinates agents with different sensing, computing, and action capabilities across the interpretation, execution, and feedback stages of healthcare tasks. Its main characteristics and hierarchical architecture are introduced below.
\subsection{Main Characteristics of the Proposed Framework}

%多模态情景理解与交互
\textbf{Multimodal contextual understanding and interaction:} The system combines multimodal observations and natural-language instructions with patient background, recent activity, and care objectives to interpret the current situation~\cite{tu2024generalist}. It links observations across time and locations to obtain complementary evidence while retaining their sources and uncertainty, distinguishing observed facts from information requiring verification. Interaction with patients and clinical staff helps clarify requirements, while knowledge of reachable locations and feasible actions guides the acquisition of supplementary evidence.

%风险评估和事件触发
\textbf{Autonomous execution and risk response:} The system identifies potential risks from observations and task requirements and autonomously organizes supplementary sensing and responses without continuous human monitoring. For events that could have severe consequences, it can issue alerts while conducting verification, even when evidence remains incomplete. It adjusts subsequent actions as new evidence becomes available and requests intervention from clinical staff when necessary.

%灵活协调
\textbf{Flexible collaboration:} Collaboration arrangements adapt dynamically to task requirements, capability complementarity, and resource states~\cite{wang2026multiagent}. Team membership and the division of responsibilities are not fixed in advance; members can be added, replaced, or released as tasks progress. When devices fail, resources become insufficient, or task requirements change, unfinished work can be reassigned to members with the required capabilities to maintain task continuity.

%持续学习与演进
\textbf{Continuous learning and evolution:} Agents accumulate experience from observations, execution outcomes, and feedback from healthcare staff to improve situational assessment and execution strategies. Immediate feedback guides adjustments to the current task, while validated experience is used to update local models and strategies and is reported to the BS for consolidation and sharing. When the link quality to the BS is poor, agents can share this experience with neighboring agents, which then forward it to the BS.

%本地层的名字不好听，后边要改
\subsection{Architecture}
As shown in Fig.~1, the framework comprises a local layer consisting of robot agents and a base-station layer in which a world model is deployed. The local layer is responsible for autonomous execution and intra-team coordination, while the base-station layer handles global task orchestration and cross-team resource coordination. The two layers interact through task assignment and execution feedback.
\subsubsection{Local layer} 

Local agents invoke their tools or execute appropriate strategies according to task requirements and on-site conditions. They perform sensing and movement and interact with patients or healthcare staff to inquire about patients’ conditions, clarify task requirements, and collect feedback. New observations and feedback guide subsequent actions. Based on the task objectives assigned by the BS, the local team autonomously decomposes tasks, assigns responsibilities, and coordinates intra-team resources subject to response deadlines and resource budgets, considering member capabilities, resource states, and task dependencies. An agent serving as the team coordinator manages scheduling. The team reports observations, execution progress, and resource usage to the BS, which coordinates requests that exceed the team’s capabilities or resource budget.

\subsubsection{Base-Station Layer} The BS agent integrates observations from local teams with patient context, care requirements, and current task states to assess risk, evidence sufficiency, and response urgency, and determine whether supplementary sensing, on-site verification, or other responses are required. The BS specifies task objectives, priorities, response deadlines, and overall resource budgets, and assigns tasks to suitable local teams or agents.

Using historical monitoring data, the spatiotemporal distribution of events, and records of task duration and resource consumption, the BS employs the world model to predict near-term support demand, resource utilization, and agent availability. These predictions guide the advance deployment of idle agents to areas of anticipated high demand and the reservation of communication and computing resources as needed. Task assignment also considers when agents are expected to complete their current tasks and the time required to reach the target location, to reduce waiting when multiple demands arise.

During execution, local teams report evidence, interaction outcomes, and progress updates. The BS uses this feedback to reassess the situation, refine predictions, and determine whether to issue supplementary tasks, revise requirements, deploy additional support, or conclude tasks. When intervention by healthcare staff is required, the BS consolidates relevant evidence and completed actions for notification or review. Validated task outcomes and feedback from healthcare staff are retained to improve subsequent assessments, predictions, and task assignment.

\section{Local Autonomous Execution}

\subsection{Task Interpretation, Execution, and Adaptation}
The local agent first interprets its assigned task to identify the task target, objectives, execution conditions, and completion criteria. A large language model (LLM) combines user requirements, on-site observations, and relevant context to identify the required operations and information gaps. For example, patient guidance requires information about the destination, route conditions, and the patient’s assistance needs, whereas suspected-fall verification requires identifying the individual involved, the event time, and the states requiring verification. The analysis results are shared within the team to guide subtask assignment and execution planning.

The LLM then translates task requirements into specific operations using task templates, agent capabilities, and available tools, identifying subtask dependencies and resource requirements. Different tasks require different combinations of tools and strategies: patient guidance involves localization, navigation, and human–machine interaction; medical supply delivery involves transportation and handover; and anomaly verification requires selecting sensing modalities and analysis models. The team determines member responsibilities and execution order based on members’ locations, capabilities, and resource states, and checks whether the plan satisfies task requirements, response deadlines, and resource budgets.

During execution, agents perform the corresponding operations through tool interfaces or existing strategies and track task progress using the returned results. When execution conditions change or outcomes deviate from task objectives, agents adjust tool selection, action plans, or resource allocation and request assistance within the team when necessary. For example, agents may adjust their paths when passage is blocked or acquire additional observations when verification evidence is insufficient. Execution results, adjustments, and unresolved issues are reported as required, allowing the team and the BS to coordinate subsequent actions.

After execution, agents associate task contexts, actions taken, and confirmed outcomes to identify effective execution strategies and their applicability conditions, and use the associated data to update local models. Validated model and strategy updates are applied to subsequent tasks, while the resulting experience and updates are reported to the BS. Other agents incorporate shared experience according to their own tasks and device capabilities to improve local execution.
\subsection{Key Elements}

\subsubsection{\textbf{Token Communication}}

A large number of terminal devices and frequent interactions generate substantial feedback traffic, which significantly increases the communication burden~\cite{qin2024semantics}. To address this, observations and task information intended for sharing are encoded into compact token representations, which are selected, merged, and compressed according to task relevance and observation redundancy. The number of transmitted tokens and their representation precision are further adapted to link conditions and response deadlines. Reusing available context can additionally reduce redundant information exchange. For example, during continuous monitoring, tokens associated with state changes and critical events can be prioritized, limiting repeated transmission of largely unchanged scene information. Receiving agents interpret these tokens using shared representation rules and local context to support subsequent information fusion and task execution. By jointly considering task relevance, representation compactness, and interaction frequency, token communication aims to reduce communication overhead while preserving the information required for effective coordination among devices.

\subsubsection{\textbf{Integrated Sensing, Communication, Computing, and Control (ISCCC)}}

ISCCC supports collaborative task execution by jointly coordinating sensing configurations, information transmission, computational processing, and physical actions~\cite{wen2025iscc}. In the communication dimension, local agents adapt the transmitted content and data volume to link conditions and task deadlines. In the sensing dimension, appropriate sensing modalities and sampling strategies are selected according to task-specific accuracy requirements. In the computing dimension, available computing resources and accuracy requirements guide model selection and inference configuration. In the control dimension, agents adjust robot positions and sensor orientations to modify information acquisition conditions. These actions change the observation conditions and communication links, while new observations and operational feedback guide subsequent decision-making. Consequently, the agents within the team jointly optimize perception and transmission configurations, computational offloading and action schedules, forming a closed-loop coordination mechanism capable of adapting to dynamic environments.

\subsubsection{\textbf{Distributed Deployment}}
Distributed deployment incorporates knowledge distillation to transfer task-relevant knowledge from large models to lightweight models, with models and functions deployed according to device computing capabilities, data locations, and response requirements. Lightweight models on terminal devices perform feature extraction and real-time detection, while more powerful computing nodes within the team support complex reasoning and task understanding. Nodes collaborate through on-demand offloading and result sharing to complete tasks~\cite{park2026latency}.

\section{Collaborative Orchestration and World Model Updating}

Cross-team orchestration requires evaluating the effects of agent reassignment and resource allocation on current and subsequent tasks. This section presents prediction-based collaborative orchestration and experience-based updating, and explains how world models and large-model-driven reinforcement learning support orchestration decisions.

\subsection{Collaborative Orchestration and Updating}

The BS identifies tasks by combining service requirements from healthcare staff with predicted demand. When predictions indicate that existing arrangements may not meet demand, the BS generates supplementary tasks or initiates reorchestration. For events involving patient abnormalities, the BS immediately issues a preliminary alert containing available evidence and information requiring verification, while concurrently organizing verification. Healthcare staff may provide additional context, adjust priorities, or request on-site assistance. The large model at the BS translates these requirements into task descriptions suitable for evaluating candidate arrangements, specifying completion criteria, response deadlines, and execution constraints to guide subsequent team selection and resource allocation.

Team selection first screens candidate agents according to required capabilities and response deadlines, then constructs alternative agent combinations and resource configurations. Agents’ expected completion times for their current tasks, together with the time required to reach the target location, determine the earliest possible start time of a new task. Allocated communication and computing resources affect subsequent processing and interaction delays. The world model predicts task completion outcomes, execution times, and resource consumption for each candidate arrangement. The BS compares how well these arrangements satisfy task requirements and determines the participating agents and team budgets. For example, delivery tasks require joint consideration of transport capabilities, expected arrival times, and delivery deadlines, whereas anomaly verification requires assessing whether the selected agents can provide complementary evidence and complete processing within the required time.

When multiple tasks run concurrently, orchestration must also weigh the benefits of supporting new tasks against the effects of resource transfers on ongoing tasks. Reassigning an agent may delay its original task, while increasing one team’s budget may prolong processing or transmission times for other teams. The BS therefore considers task priorities, remaining time before deadlines, and predicted completion outcomes to determine whether resource adjustments are necessary and feasible. Advance deployment and resource reservation are included in this assessment: deployment is scheduled according to the predicted time and location of demand and the travel time required by agents, while accounting for the effects of early resource commitments on current services. When execution progress deviates from predictions, the BS reassesses the affected tasks and revises agent assignments or resource budgets.

The BS further consolidates execution records from different teams and compares the outcomes of similar tasks under varying device capabilities, environmental conditions, and resource configurations. Recurring delays or capability limitations help identify weaknesses in existing orchestration policies, while consistently effective experience is used to refine the planning context and strategy library. Discrepancies between predicted and actual outcomes provide a basis for calibrating the world model. Shared experience retains its applicability conditions, and receiving teams validate distributed strategies or model updates according to their capabilities and operating environments. Subsequent execution outcomes are used to evaluate these updates, supporting experience reuse across teams and improvements to orchestration policies.

\begin{figure*}[!t]
    \centering
    \includegraphics[width=0.99\textwidth]{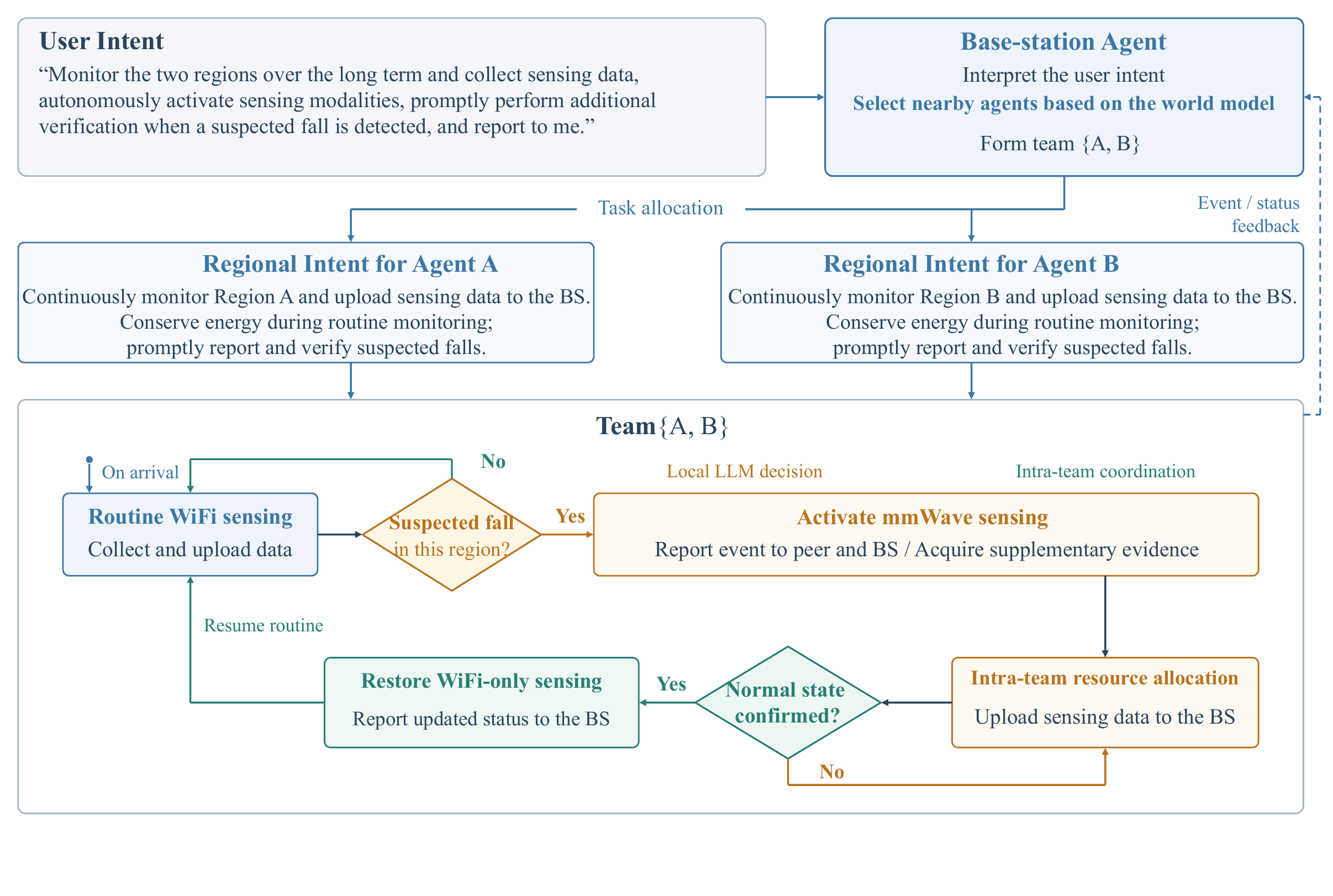}
    \caption{The workflow of the case study.}
    \label{case_study_2}
\end{figure*}
\subsection{Key Elements}

\subsubsection{\textbf{Digital Twin Construction and Physically Constrained Prediction}} Through observation alignment, state estimation, and incremental synchronization, the digital twin maintains a unified digital representation of patients, the environment, tasks, agents, and network resources, together with state update timestamps~\cite{wu2026digitaltwin}. Using synchronized states and candidate orchestration plans as inputs, the world model learns how task and resource states evolve in response to actions. It predicts task progress, completion times, and resource occupancy to support comparisons among candidate plans.

Predictions are constrained by the environment layout, movement capabilities, and resource limits. Changes in agent positions must conform to traversable areas and movement conditions, expected arrival times must be consistent with feasible paths and speed ranges, and communication and computing processes must satisfy available capacity and energy constraints. These constraints restrict implausible state transitions and help identify candidate plans that cannot satisfy task requirements. Execution feedback continuously corrects the current states represented in the digital twin. Discrepancies between predicted and actual execution times, resource consumption, and task outcomes are used to calibrate the world model, allowing subsequent predictions to reflect changes in on-site conditions and execution capabilities.
\subsubsection{\textbf{Large-Model-Driven Reinforcement Learning}} The large model combines task completion criteria with measurable execution metrics to assist in constructing task-specific reward signals and translating requirements from healthcare staff into constraints for policy learning. Reinforcement learning takes task progress, agent availability, and resource states as inputs, with agent assignment, task scheduling, and team budget adjustment as decision actions, to learn orchestration policies for different service requirements. Rewards incorporate task completion quality, response latency, and resource consumption, reflecting the evaluation priorities of different tasks.

The world model generates predicted trajectories under candidate arrangements, enabling the policy to evaluate the cumulative effects of current agent reassignments and resource commitments on subsequent task completion and resource availability~\cite{hafner2025world}. These trajectories are combined with actual execution experience to update the policy. Capability compatibility, physical feasibility, and resource limits are enforced through action feasibility checks, avoiding sole reliance on reward penalties to handle infeasible decisions. The large model uses execution outcomes and feedback from healthcare staff to assist in refining task representations and reward design. Updated policies are evaluated before being used for subsequent orchestration, and their effectiveness is assessed through actual execution outcomes.

\section{case study}
To evaluate the roles of local autonomous response and intra-team resource coordination in healthcare monitoring, this case study establishes a closed loop between sensing and communication for abnormal events. The experiments use WiFi and millimeter-wave sensing data from the publicly available XRF55 dataset~\cite{wang2024xrf55}, together with pretrained X-Fi sensing models~\cite{chen2025xfi}. Each agent runs its own local instance of Qwen3-8B~\cite{yang2025qwen3} to support task execution. The sensing models identify anomalies in observations, while the large language model generates decisions within a predefined action set based on structured sensing results and task states. These decisions are executed through tool calls for mode switching, status reporting, and bandwidth configuration. Wireless transmission is implemented through channel simulation.

\begin{figure}[!t]
    \centering
    \includegraphics[width=0.46\textwidth]{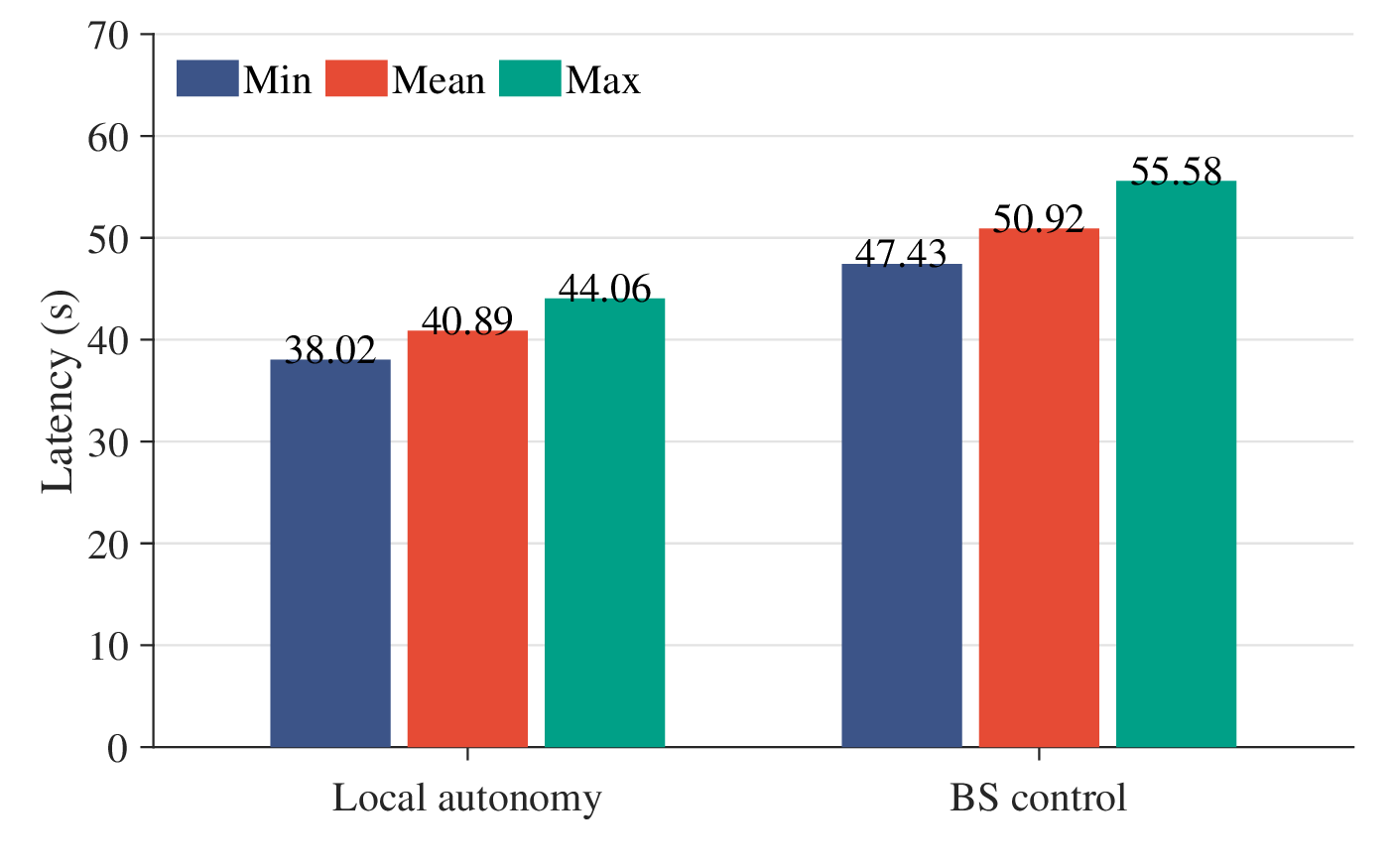}
    \caption{Delivery Latency under Local Autonomy and BS Control.}
    \label{case_study_3}
\end{figure}

As illustrated in Fig.~2, the experiment considers a monitoring team comprising two agents, each responsible for one region. The BS assigns monitoring tasks and allocates communication resources to the team as a whole, while team members autonomously adjust task execution and intra-team resource allocation based on sensing results. Under normal conditions, both regions use WiFi-only sensing and share uplink bandwidth to upload observations. When a suspected fall is detected in one region, the corresponding agent autonomously activates supplementary millimeter-wave sensing and reports the event to both its teammates and the BS. Within the allocated bandwidth budget, the team adjusts the bandwidth allocation weights of the alarm region and the normal region from 1:1 to 2:1, prioritizing the upload of supplementary evidence without waiting for further BS instructions. Once evidence of recovery is obtained, the team restores WiFi-only sensing and equal bandwidth allocation, dynamically adapting sensing and communication resources to monitoring needs. Throughout this process, monitoring and uploading in the normal region continue, while the BS maintains awareness of the team’s status through event reports and execution feedback.

To evaluate the latency benefit of local autonomous response, wireless-link simulations are first conducted for the region experiencing an abnormal event. The distance between its agent and the BS is set to 300 m, and the total bandwidth is 10 MHz. The wireless link incorporates path loss and Rayleigh block fading, with a path-loss exponent of 3, a fading-block duration of 50 ms, and a transmit power of 20 dBm. Timing begins when the initial 4 MB of WiFi data containing anomaly information becomes available locally, before anomaly assessment has been completed. The anomaly assessment time is set to 1 s for both schemes. Under local autonomy, the agent initiates 10 s of supplementary acquisition after completing the assessment, then uploads the newly acquired 4 MB of WiFi data and 8 MB of millimeter-wave data upon completion of acquisition. Under BS control, the initial data are first uploaded for BS assessment, after which the BS issues an instruction to initiate the same acquisition and upload process. Latency is measured until the BS receives all supplementary data. With all other parameters fixed, Monte Carlo simulations are conducted over 5,000 independent channel realizations. Within each trial, both schemes use identical channel traces to obtain the minimum, mean, and maximum evidence-delivery latency.

Building on this, we conduct an agent-driven dynamic control experiment to validate the system’s ability to autonomously adjust sensing modes and intra-team communication resources in response to abnormal events while maintaining continuous routine monitoring. The experiment simulates the following high-level task intent provided to the BS: “Monitor the two regions over the long term and collect sensing data, autonomously activate sensing modalities, promptly perform additional verification when a suspected fall is detected, and report the event to me.” The BS first assigns tasks based on the distances between agents and target regions, selecting nearby agents to cover the two regions and issuing monitoring requirements. Upon arrival at their assigned regions, the agents combine predefined task policies with the locally deployed Qwen3-8B model to autonomously perform the sensing-mode switching and intra-team bandwidth coordination described above, based on sensing results and regional operating states.

We assume that the agents in the two regions are at equal distances from the BS. The experiment is then repeated 30 times, recording the times of alarm generation, intra-team control decisions, and resource-configuration application, as well as the amount of data received by the BS from each region within every 0.5 s interval. Results from corresponding time intervals are averaged across runs to analyze the response to abnormal events and the changes in data transmission from the two regions under shared bandwidth constraints. The two experiments evaluate the roles of local autonomous processing and intra-team collaboration in terms of evidence-delivery latency and dynamic resource control, respectively.

\begin{figure}[!t]
    \centering
    \includegraphics[width=0.46\textwidth]{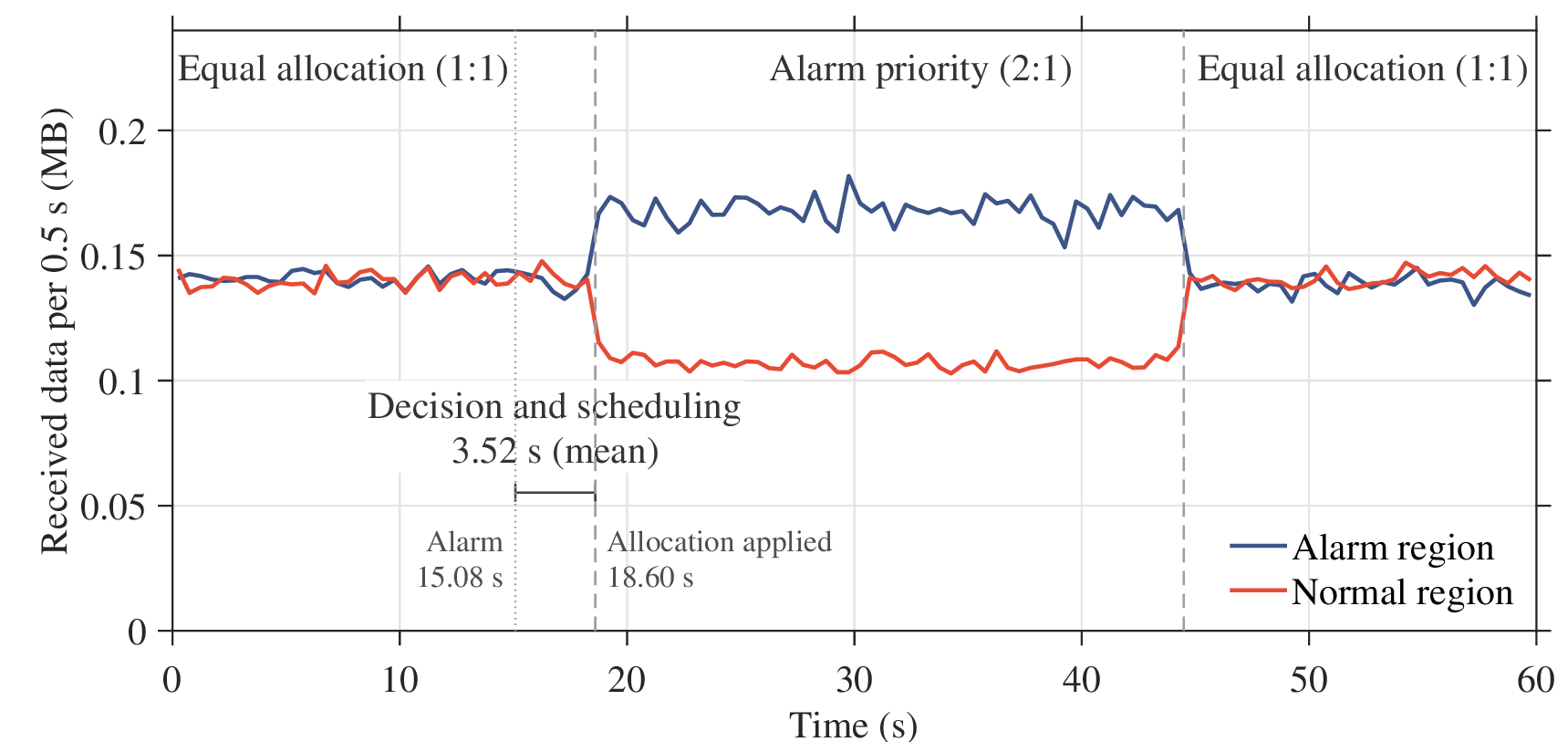}
    \caption{Received Data Volume versus Time.}
    \label{case_study_4}
\end{figure}

Fig.~3 shows that local autonomy reduces mean evidence-delivery latency from 50.92 to 40.89 s, a reduction of approximately 19.7\%. Under the evaluated workflow, local assessment initiates supplementary sensing without waiting for the initial data upload and a BS decision, shortening the path to evidence delivery.

Fig.~4 shows a mean decision-and-scheduling interval of 3.52 s. Changing allocation weights from 1:1 to 2:1 prioritizes the alarm region while maintaining uploads from the normal region at a reduced rate; equal allocation is restored following recovery evidence. This event-driven reconfiguration adapts shared communication resources to changing sensing demands while sustaining routine reporting.

\section{Open Problems and Future Directions}
Future research should address evidence exchange, resource orchestration, and reliable adaptation to sustain healthcare monitoring service loops under changing patient states, device capabilities, and network conditions.

First, heterogeneous observations differ in coverage, timing, and reliability, while noise and information compression can obscure evidence needed for verification. Future work should develop task-aware representations that retain provenance and uncertainty while reducing redundancy. Identified information gaps should guide supplementary sensing, with event risk and response deadlines determining whether to continue observation, conclude verification, or request clinical assistance.

Second, concurrent events create competition between supplementary sensing and routine monitoring. Robot movement, changing links, and uncertain execution times further complicate resource allocation. Cross-layer scheduling should jointly consider task priorities, evidence requirements, and response deadlines when coordinating sensing, bandwidth, computation, and actions. Coordination between local teams and the base station should support prompt adjustments while limiting overhead and preserving monitoring elsewhere.

Finally, experience acquired under one patient or device configuration may not transfer reliably to another, and unverified feedback can propagate errors across agents. Future research should use confirmed outcomes and clinical feedback to guide adaptation while retaining the conditions under which experience was obtained. Model and policy updates require performance evaluation, degradation detection, and rollback mechanisms, with clear boundaries between autonomous updates and human review.
\section{Conclusion}
This article presented an event-driven multi-agent framework for healthcare IoT that integrates agent-side local intelligence with base-station-side global coordination. By connecting contextual task understanding, collaborative execution, and resource orchestration, the framework enables local teams to respond to changing task conditions while maintaining alignment with shared objectives and resource constraints. World-model-enabled prediction supports proactive team formation and task allocation, while execution feedback informs updates to models and strategy libraries across teams. A healthcare monitoring case study illustrated the effectiveness of local autonomy and intra-team resource coordination within the proposed framework. Future research should further improve the framework’s reliability under changing task demands and resource constraints, supporting its deployment across diverse healthcare services.

\bibliographystyle{IEEEtran}
\bibliography{references_2026_updated}

@article{tu2024generalist,
  author        = {Tu, Tao and Azizi, Shekoofeh and Driess, Danny and Schaekermann, Mike and Amin, Mohamed and Chang, Pi-Chuan and Carroll, Andrew and Lau, Chuck and Tanno, Ryutaro and Ktena, Ira and Palepu, Anil and Mustafa, Basil and Chowdhery, Aakanksha and Liu, Yun and Kornblith, Simon and Fleet, David and Mansfield, Philip and Prakash, Sushant and Wong, Renee and Virmani, Sunny and Semturs, Christopher and Mahdavi, Sara and Green, Bradley and Dominowska, Ewa and Ag{\"u}era y Arcas, Blaise and Barral, Joelle and Webster, Dale and Corrado, Greg and Matias, Yossi and Singhal, Karan and Florence, Pete and Karthikesalingam, Alan and Natarajan, Vivek},
  title         = {Towards Generalist Biomedical {AI}},
  journal       = {NEJM AI},
  volume        = {1},
  number        = {3},
  year          = {2024},
  note          = {Art. no. AIoa2300138},
  doi           = {10.1056/AIoa2300138},
  url           = {https://ai.nejm.org/doi/full/10.1056/AIoa2300138},
}

@article{wang2024xrf55,
  title={{Xrf55}: A radio frequency dataset for human indoor action analysis},
  author={Wang, Fei and Lv, Yizhe and Zhu, Mengdie and Ding, Han and Han, Jinsong},
  journal={Proceedings of the ACM on Interactive, Mobile, Wearable and Ubiquitous Technologies},
  volume={8},
  number={1},
  pages={1--34},
  year={2024},
  publisher={ACM, New York, NY, USA}
}

@article{wen2025iscc,
  author        = {Wen, Dingzhu and Zhou, Yong and Li, Xiaoyang and Shi, Yuanming and Huang, Kaibin and Letaief, Khaled B.},
  title         = {A Survey on Integrated Sensing, Communication, and Computation},
  journal       = {IEEE Commun. Surveys Tuts.},
  volume        = {27},
  number        = {5},
  pages         = {3058--3098},
  year          = {2025},
  doi           = {10.1109/COMST.2024.3521498},
  url           = {https://doi.org/10.1109/COMST.2024.3521498},
}

@article{wang2026multiagent,
  author  = {Wang, Zixiang and Gong, Mengjia and Sun, Qiyu and Xu, Jing and Mao, Shuai and Jin, Xin and Han, Qing-Long and Tang, Yang},
  title   = {Multi-Agent Systems: From Classical Paradigms to Large Foundation Model-Enabled Futures},
  journal = {IEEE/CAA J. Autom. Sinica},
  volume  = {13},
  number  = {5},
  pages   = {1007--1023},
  year    = {2026},
  doi     = {10.1109/JAS.2026.126113},
  url     = {https://doi.org/10.1109/JAS.2026.126113}
}

@inproceedings{wu2024autogen,
  author        = {Wu, Qingyun and Bansal, Gagan and Zhang, Jieyu and Wu, Yiran and Li, Beibin and Zhu, Erkang and Jiang, Li and Zhang, Xiaoyun and Zhang, Shaokun and Liu, Jiale and Awadallah, Ahmed and White, Ryen W. and Burger, Doug and Wang, Chi},
  title         = {{AutoGen}: Enabling Next-Gen {LLM} Applications via Multi-Agent Conversations},
  booktitle     = {Proc. Conf. Language Modeling (COLM)},
  year          = {2024},
  url           = {https://openreview.net/forum?id=BAakY1hNKS},
}

@article{hager2024clinical,
  author        = {Hager, Paul and Jungmann, Friederike and Holland, Robbie and Bhagat, Kunal and Hubrecht, Inga and Knauer, Manuel and Vielhauer, Jakob and Makowski, Marcus and Braren, Rickmer and Kaissis, Georgios and Rueckert, Daniel},
  title         = {Evaluation and Mitigation of the Limitations of Large Language Models in Clinical Decision-Making},
  journal       = {Nat. Med.},
  volume        = {30},
  pages         = {2613--2622},
  year          = {2024},
  doi           = {10.1038/s41591-024-03097-1},
  url           = {https://doi.org/10.1038/s41591-024-03097-1},
}

@article{qin2024semantics,
  author        = {Qin, Zhijin and Liang, Le and Wang, Zijing and Jin, Shi and Tao, Xiaoming and Tong, Wen and Li, Geoffrey Ye},
  title         = {{AI} Empowered Wireless Communications: From Bits to Semantics},
  journal       = {Proc. IEEE},
  volume        = {112},
  number        = {7},
  pages         = {621--652},
  year          = {2024},
  doi           = {10.1109/JPROC.2024.3437730},
  url           = {https://doi.org/10.1109/JPROC.2024.3437730},
}

@article{park2026latency,
  author  = {Park, Gyeongmuk and Lee, Seonghyeon and Park, Yeonsu},
  title   = {Minimizing Response Latency in {LLM}-Based Agent Systems: A Comprehensive Survey},
  journal = {IEEE Access},
  volume  = {14},
  pages   = {26140--26168},
  year    = {2026},
  doi     = {10.1109/ACCESS.2026.3664226},
  url     = {https://doi.org/10.1109/ACCESS.2026.3664226}
}

@article{wu2026digitaltwin,
  author  = {Wu, Qiong and Xie, Yu and Fan, Pingyi and Qin, Dong and Wang, Kezhi and Cheng, Nan and Letaief, Khaled B.},
  title   = {Large Language Model-Based Task Offloading and Resource Allocation for Digital Twin Edge Computing Networks},
  journal = {IEEE Trans. Mobile Comput.},
  volume  = {25},
  number  = {7},
  pages   = {10290--10301},
  year    = {2026},
  doi     = {10.1109/TMC.2026.3664866},
  url     = {https://doi.org/10.1109/TMC.2026.3664866}
}

@article{hafner2025world,
  author        = {Hafner, Danijar and Pasukonis, Jurgis and Ba, Jimmy and Lillicrap, Timothy},
  title         = {Mastering Diverse Control Tasks through World Models},
  journal       = {Nature},
  volume        = {640},
  pages         = {647--653},
  year          = {2025},
  doi           = {10.1038/s41586-025-08744-2},
  url           = {https://doi.org/10.1038/s41586-025-08744-2},
}

@inproceedings{chen2025xfi,
  author        = {Chen, Xinyan and Yang, Jianfei},
  title         = {{X-Fi}: A Modality-Invariant Foundation Model for Multimodal Human Sensing},
  booktitle     = {Proc. Int. Conf. Learning Representations (ICLR)},
  year          = {2025},
  url           = {https://proceedings.iclr.cc/paper_files/paper/2025/hash/f25602918e8a0d0c86e3c752ecfbbaa1-Abstract-Conference.html},
}

@misc{yang2025qwen3,
  author        = {Yang, An and Li, Anfeng and Yang, Baosong and Zhang, Beichen and Hui, Binyuan and Zheng, Bo and Yu, Bowen and Gao, Chang and Huang, Chengen and Lv, Chenxu and Zheng, Chujie and Liu, Dayiheng and Zhou, Fan and Huang, Fei and Hu, Feng and Ge, Hao and Wei, Haoran and Lin, Huan and Tang, Jialong and Yang, Jian and Tu, Jianhong and Zhang, Jianwei and Yang, Jianxin and Yang, Jiaxi and Zhou, Jing and Zhou, Jingren and Lin, Junyang and Dang, Kai and Bao, Keqin and Yang, Kexin and Yu, Le and Deng, Lianghao and Li, Mei and Xue, Mingfeng and Li, Mingze and Zhang, Pei and Wang, Peng and Zhu, Qin and Men, Rui and Gao, Ruize and Liu, Shixuan and Luo, Shuang and Li, Tianhao and Tang, Tianyi and Yin, Wenbiao and Ren, Xingzhang and Wang, Xinyu and Zhang, Xinyu and Ren, Xuancheng and Fan, Yang and Su, Yang and Zhang, Yichang and Zhang, Yinger and Wan, Yu and Liu, Yuqiong and Wang, Zekun and Cui, Zeyu and Zhang, Zhenru and Zhou, Zhipeng and Qiu, Zihan},
  title         = {{Qwen3} Technical Report},
  year          = {2025},
  howpublished  = {arXiv:2505.09388},
  doi           = {10.48550/arXiv.2505.09388},
  url           = {https://arxiv.org/abs/2505.09388},
}
\end{document}